\PassOptionsToPackage{table, svgnames}{xcolor}

\documentclass[11pt]{article}

\usepackage[final]{acl}

\usepackage{times}
\usepackage{latexsym}

\usepackage[T1]{fontenc}

\usepackage[utf8]{inputenc}

\usepackage{microtype}

\usepackage{inconsolata}

\usepackage{graphicx}

\usepackage{amssymb}

\usepackage{amsmath}
\newtheorem{theorem}{Theorem}
\newtheorem{definition}{Definition}
\newtheorem{proof}{Proof}

\usepackage{subcaption}

\usepackage{booktabs}
\usepackage{multirow}
\usepackage{tcolorbox}

\title{Teaching LLMs to Know What They Don't Know Before They Try}

\author{Chuang Zhang\thanks{Equal contribution.},\quad Yihao Wei\footnotemark[1],\quad Zhiming Ma\footnotemark[1],\quad Henan Wang,\quad Junyi Liu \\
Amazon Web Services \\
\texttt{\{zhangchg, weiyihao, zhimingm, henanwang, junyiliu\}@amazon.com}
}

\begin{document}
\maketitle

\begin{abstract}
Large language models (LLMs) frequently produce confident yet incorrect answers, particularly after reinforcement learning (RL) post-training. Existing confidence calibration methods either require costly repeated sampling or couple confidence estimation with answer generation, limiting their practical applicability. In this paper, we propose \textbf{Reinforcement Learning with Confidence Calibration (RLCC)}, a training framework that teaches LLMs to produce well-calibrated confidence scores alongside their reasoning. Our key insight is that LLMs can learn to assess their likelihood of solving a problem \emph{before} generating any solution---mirroring the human ability to form an intuitive judgment upon first reading a question. We introduce a group-level L1 confidence reward and prove it is a proper scoring rule, guaranteeing that truthful confidence reporting is optimal. Through a systematic study of confidence placement---before versus after the answer---we show that before-answer confidence achieves calibration quality competitive with after-answer confidence while enabling more efficient inference in routing and cascading scenarios. Extensive experiments across two model families (1.5B--32B parameters) and six reasoning benchmarks demonstrate that RLCC simultaneously improves reasoning ability and calibration, reducing Expected Calibration Error by up to 65\% relative to base models (51\% relative to standard RL baselines).
\end{abstract}

\section{Introduction}
\label{sec:introduction}

\begin{figure*}[t]
\centering
\includegraphics[width=1\linewidth]{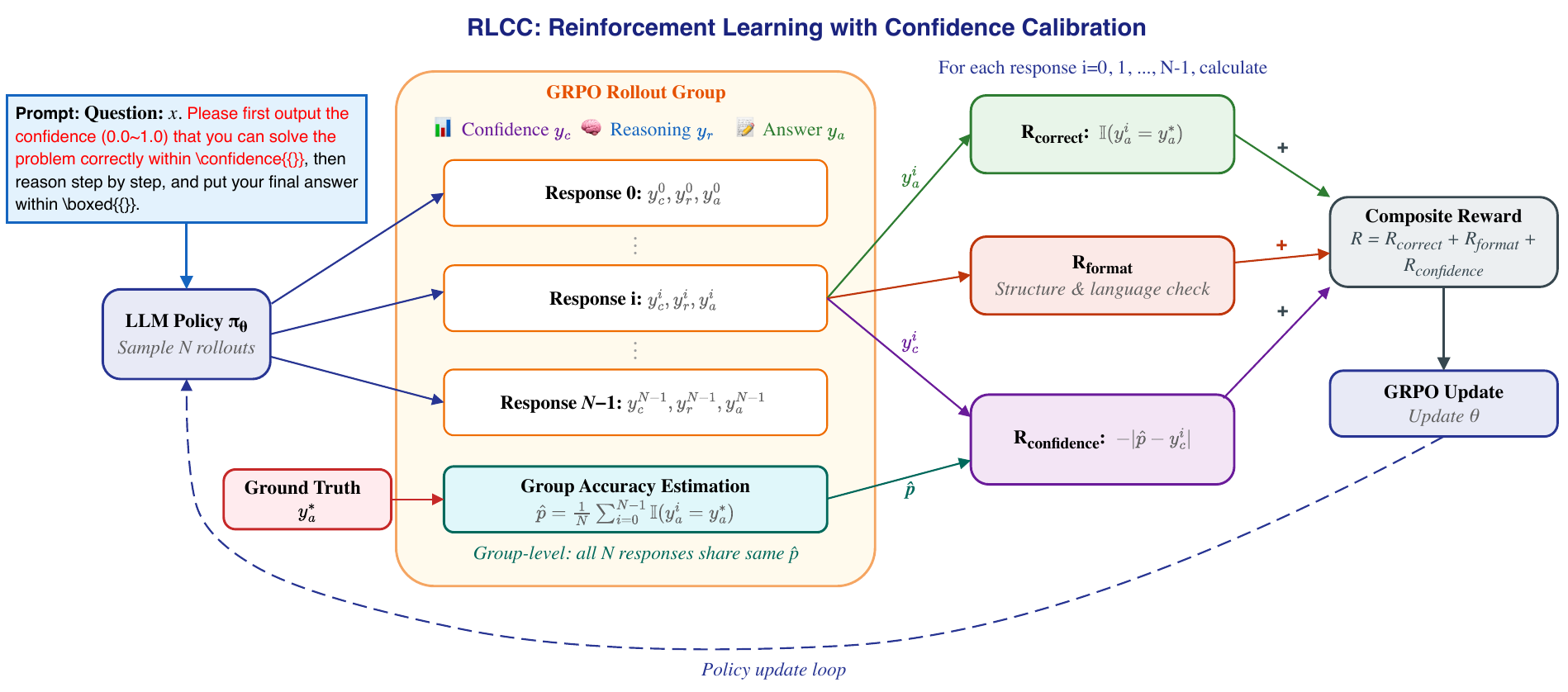}
\caption{Overview of RLCC training. For each input question, the LLM 
policy $\pi_\theta$ samples a group of $N$ responses, each containing a 
confidence score $y_c$, reasoning steps $y_r$, and a final answer $y_a$. 
Each response receives a composite reward $R = R_{\text{correct}} + 
R_{\text{format}} + R_{\text{confidence}}$: the correctness reward 
$R_{\text{correct}}$ checks the answer against the ground truth; the 
format reward $R_{\text{format}}$ enforces structural and language 
constraints; and the confidence calibration reward 
$R_{\text{confidence}} = -|\hat{p} - y_c|$ penalizes the deviation between 
the verbalized confidence and the group accuracy estimate 
$\hat{p} = \frac{1}{N}\sum_i \mathbb{I}(y_a^i = y_a^*)$. Crucially, 
$\hat{p}$ is computed at the \emph{group level}---all $N$ responses to the 
same question share the same calibration target, regardless of individual 
correctness. The normalized advantages are then used to update the policy 
via GRPO.}
\label{fig:rlcc_training}
\end{figure*}

Large language models (LLMs) have achieved impressive performance on complex reasoning tasks, from Olympiad-level mathematics to sophisticated code generation~\cite{deepseekai2025deepseekr1incentivizingreasoningcapability,qwen2025qwen25technicalreport}. Despite these advances, LLMs remain prone to hallucination, often producing confident yet incorrect answers even when they lack the requisite knowledge. Such overconfidence can have serious consequences in high-stakes domains including medical diagnosis, legal reasoning, and scientific research. It is therefore essential to enable LLMs to recognize the boundaries of their own capabilities and faithfully express their confidence in the answers they provide.

A growing body of work has observed that LLMs tend to become overconfident after post-training~\cite{xiong2024llmsexpressuncertaintyempirical, yang2024verbalizedconfidencescoresllms, epstein2025llmsoverconfidentevaluatingconfidence}, motivating a variety of confidence calibration techniques. \emph{Sampling-based} approaches estimate confidence by drawing multiple responses and measuring their consistency~\cite{xiong2024llmsexpressuncertaintyempirical, lyu2026calibratinglargelanguagemodels}, but incur substantial inference overhead. \emph{Probing-based} methods train a classifier on internal representations~\cite{radharapu2025calibratingllmjudgeslinear}, but introduce an auxiliary module and have been shown to underperform verbalized confidence scores~\cite{zhang-etal-2026-confidence, damani2025binaryrewardstraininglms}. More recently, \emph{training-based} methods directly calibrate verbalized confidence through supervised fine-tuning~\cite{li2025conftunertraininglargelanguage} or reinforcement learning (RL) with calibration rewards~\cite{zhang-etal-2026-confidence, damani2025binaryrewardstraininglms, stangel2025rewardingdoubtreinforcementlearning}. However, these approaches require the model to emit a confidence score \emph{after} producing its reasoning and answer, implicitly treating confidence as derived from the generated response. This coupling incurs unnecessary inference cost when only the confidence score is needed---for example, in routing decisions where a system must quickly determine which model should handle a query.

In this paper, we show that LLMs can be trained to express well-calibrated confidence \emph{before} attempting to solve a problem, mirroring the human ability to form an intuitive judgment upon first reading a question---a form of metacognitive awareness that does not require working through the full solution. Our approach, \textbf{Reinforcement Learning with Confidence Calibration (RLCC)}, augments RL with verifiable rewards (RLVR) with a confidence calibration reward that encourages honest confidence reporting.

Our contributions are as follows:

1. We propose RLCC with a novel \emph{group-level L1 confidence reward}, which we prove is a proper scoring rule---guaranteeing that truthful reporting maximizes expected reward---and show yields stable optimization empirically.

2. We demonstrate that LLMs can produce well-calibrated confidence \emph{before} generating any answer (\textbf{Before-Answer} placement). A systematic $2{\times}2$ study over training and inference placements shows Before-Answer confidence achieves calibration competitive with After-Answer, while decoupling confidence estimation from answer generation for more efficient inference.

3. We conduct extensive experiments across four model families and six benchmarks spanning mathematics, science, and commonsense reasoning. RLCC consistently improves both reasoning accuracy and calibration, reducing Expected Calibration Error (ECE) by up to 65\% over base models and 51\% over RLVR baselines.

\vspace{-3pt}
\section{Related Work}
\label{sec:related_work}

\textbf{RL for LLM Reasoning.}
Reinforcement learning has become a key technique for improving LLM reasoning on tasks with verifiable rewards such as mathematics and code~\cite{deepseekai2025deepseekr1incentivizingreasoningcapability,shao2024deepseekmath}. Group Relative Policy Optimization (GRPO) has emerged as a practical alternative to PPO by eliminating the value model and using group-relative advantages~\cite{shao2024deepseekmath}. Recent studies show that standard GRPO can produce systematically overconfident probability estimates~\cite{DBLP:conf/iclr/LengHZ025}, motivating our study of RL as a mechanism for training calibrated confidence alongside reasoning.

\textbf{Uncertainty and Confidence Calibration.}
Reliable self-assessment is essential for LLM deployment, yet post-trained models are often poorly calibrated~\cite{DBLP:conf/iclr/LengHZ025,DBLP:conf/emnlp/PratoHPSC24,DBLP:conf/nips/KapoorGRCPBWDGW24}. Prior work falls into four categories: (1)~\emph{Sampling-based methods} estimate confidence from consistency across multiple generations~\cite{xiong2024llmsexpressuncertaintyempirical,lyu2026calibratinglargelanguagemodels}, but incur substantial inference cost; (2)~\emph{Verbalized confidence} methods use prompting or supervised tuning to elicit explicit confidence scores~\cite{yang2024verbalizedconfidencescoresllms,DBLP:journals/tmlr/LinHE22}; (3)~\emph{Introspection-based methods} infer uncertainty from internal representations via hidden-state probes~\cite{DBLP:conf/emnlp/AzariaM23,radharapu2025calibratingllmjudgeslinear}, though they introduce auxiliary modules; and (4)~\emph{Training-based calibration} directly optimizes confidence during learning via RL with proper scoring rules~\cite{stangel2025rewardingdoubtreinforcementlearning,damani2025binaryrewardstraininglms}. Closest to our work, \cite{DBLP:conf/nips/KapoorGRCPBWDGW24} and \cite{damani2025binaryrewardstraininglms} demonstrate that uncertainty estimation must be explicitly taught rather than merely elicited. Our work introduces two key differences: (1)~a \emph{group-level} L1 reward that we prove is proper; and (2)~a focus on predicting confidence \emph{before} generating any solution, decoupling confidence estimation from answer generation.


\paragraph{Metacognition in LLMs.}
A related line of work investigates whether LLMs possess self-knowledge
about their own capabilities. \citet{kadavath2022language} and
\citet{yin2023large} show that LLMs can, to some extent, predict their own
correctness via prompted self-evaluation. Recent work extends this on two
axes. On the \emph{evaluation} side, \citet{kim2025objexmt} and
\citet{iqbal2026metacognition} probe self-knowledge under realistic
deployment, while \citet{shrivastava2025prefer} find that LLMs are far
better at \emph{relative} than absolute self-assessment. On the
\emph{training} side, \citet{damani2025binaryrewardstraininglms} and
\citet{stangel2025rewardingdoubtreinforcementlearning} train models with proper-scoring-rule rewards
over verbalized confidences; \citet{jang2025verbalized} report emergent
self-verification under RL with verbalized confidence; and
\citet{yeom2026epicar} leverage knowing-unknown awareness for
self-training. Our approach differs in that we (i) train the model to form
a \emph{pre-solution} difficulty judgment rather than reflect on a
generated answer, and (ii) use a group-level proper scoring rule that we
prove is calibration-consistent.

\section{Preliminaries}
\label{sec:preliminaries}

\subsection{Proper Scoring Rules}

Proper scoring rules are loss functions that evaluate the quality of probabilistic predictions by comparing predicted probabilities to observed outcomes. A scoring rule $S(p, y)$ maps a predicted probability $p$ and the realized outcome $y \in \{0, 1\}$ to a numerical score.

\begin{definition}[Proper Scoring Rule]
A scoring rule $S(p, y)$ is \emph{proper} if the expected score is maximized when the reported probability equals the true probability, i.e., for all $p, q \in [0,1]$:
\begin{multline}
    q \cdot S(q, 1) + (1-q) \cdot S(q, 0) \\
    \geq q \cdot S(p, 1) + (1-q) \cdot S(p, 0),
\end{multline}
where $q$ denotes the true probability. It is \emph{strictly proper} if equality holds only when $p = q$.
\end{definition}

Properness guarantees that a rational agent has no incentive to misreport its belief. Classical strictly proper rules include the Brier score $S(p,y) = -(p-y)^2$ and the logarithmic score $S(p,y) = y\log p + (1-y)\log(1-p)$~\citep{gneiting2007strictly}. In the context of LLM confidence calibration, proper scoring rules provide a principled foundation for designing reward functions: if the reward is proper with respect to the model's confidence output and its correctness, optimizing this reward encourages the model to output confidence scores that faithfully reflect its true probability of being correct.

\subsection{GRPO}

Group Relative Policy Optimization (GRPO)~\citep{shao2024deepseekmath} is an RL algorithm for language model alignment that eliminates the need for a separate value model. For each input prompt $x$, GRPO samples a group of $N$ responses $\{y^0, y^1, \ldots, y^{N-1}\}$ from the current policy $\pi_\theta$. Each response $y^i$ receives a reward $R^i$, and the advantage is estimated by normalizing rewards within the group:
\begin{equation}
    \hat{A}^i = \frac{R^i - \text{mean}(\{R^j\}_{j=0}^{N-1})}{\text{std}(\{R^j\}_{j=0}^{N-1})}.
\end{equation}
The policy is updated by maximizing the clipped surrogate objective with KL regularization:
\begin{equation}
\resizebox{0.92\linewidth}{!}{$\displaystyle
\begin{split}
\mathcal{L}_{\text{GRPO}} &= \mathbb{E}_{x \sim \mathcal{D}, \{y^i\}\sim\pi_{\text{old}}}
\Bigg[ \frac{1}{N} \sum_{i=0}^{N-1} \frac{1}{|y^i|}\sum_{t=1}^{|y^i|} \\
&\quad \bigg( \min\!\big( r_t^i \hat{A}^i,\; \text{clip}(r_t^i, 1{-}\epsilon, 1{+}\epsilon) \hat{A}^i \big) - \beta\, D_{\text{KL}}(\pi_\theta \| \pi_{\text{ref}}) \bigg) \Bigg]
\end{split}
$}
\end{equation}
where $r_t^i = \pi_\theta(y_t^i | x, y_{<t}^i) / \pi_{\text{old}}(y_t^i | x, y_{<t}^i)$ is the per-token importance ratio. By deriving advantages from group-level statistics, GRPO is well-suited for tasks with verifiable rewards, and the group sampling mechanism naturally provides an estimate of per-question accuracy that we leverage for confidence calibration.

\section{Methodology}
\label{sec:methodology}

\subsection{RLCC: RL with Confidence Calibration}
\label{sec:rlcc}

Standard RL with verifiable rewards (RLVR) focuses solely on improving a model's reasoning ability. RLCC extends RLVR by adding a \emph{confidence calibration reward} that aligns the model's verbalized confidence with its actual correctness probability, along with a format reward to ensure well-structured outputs containing reasoning steps, a final answer, and a confidence score.

To elicit the desired response format, we append the following instruction after each question: \textbf{\textit{``Please first output the confidence (0.0\textasciitilde1.0) that you can solve the problem correctly within \textbackslash confidence\{\}, then reason step by step, and put your final answer within \textbackslash boxed\{\}.''}} We call this the \textbf{Before-Answer (BA)} placement, as the confidence score precedes the reasoning and answer. We also study an \textbf{After-Answer (AA)} variant where the confidence score follows the answer.

Formally, given an input question $x$, the LLM generates a confidence score $y_c \in [0, 1]$, reasoning steps $y_r$, and an answer $y_a$. Let $y^*_a$ denote the ground truth answer. The composite reward is:
\begin{equation}
    \label{eq:final_reward}
    R = R_{\text{correct}} + R_{\text{format}} + R_{\text{confidence}},
\end{equation}
where $R_{\text{correct}}=\mathbb{I}(y_a=y^*_a)$ is the binary correctness reward and $R_{\text{format}} \in [0, 1]$ enforces consistent language usage and correct output formatting.

\subsection{Group-Level L1 Confidence Reward}
\label{sec:confidence_reward}

The confidence reward $R_{\text{confidence}}$ encourages the model to generate confidence scores aligned with its true correctness probability $p$. We define it as the negative L1 distance:
\begin{equation}
\label{eq:l1_confidence_reward}
R_{\text{confidence}}(p, y_c) = -|p - y_c|.
\end{equation}

Since $p$ is unknown, we estimate it using the group accuracy during GRPO rollouts. For a question $(x, y_a^*)$, $N$ responses are sampled, and:
\begin{equation}
\label{eq:phat}
\hat{p} = \frac{1}{N}\sum_{i=0}^{N-1}\mathbb{I}(y_a^i=y_a^*).
\end{equation}
The confidence reward becomes:
\begin{equation}
\label{eq:l1_confidence_reward_est}
R_{\text{confidence}}(\hat{p}, y_c) = -|\hat{p} - y_c|.
\end{equation}

Crucially, this reward is defined at the \textbf{group level}: all sampled responses for the same question share the same target $\hat{p}$, regardless of individual correctness. This differs from \emph{sample-level} definitions in prior work~\cite{damani2025binaryrewardstraininglms, DBLP:conf/emnlp/XuWDL0CG24, stangel2025rewardingdoubtreinforcementlearning}, where $\hat{p} = \mathbb{I}(y_a^i = y_a^*)$ depends on each sample's correctness.

We prove that this group-level L1 reward is a proper scoring rule:

\begin{theorem}
\label{thm:confidence_calibration}
The group-level L1 confidence reward of Eq.~(\ref{eq:l1_confidence_reward_est}) is a proper scoring rule: the expected reward is maximized when the reported confidence $y_c$ equals the true correctness probability $p$.
\end{theorem}

For a given question, the model generates $N$ independent responses, each correct with probability $p$. The estimator is $\hat{p} = \frac{1}{N} \sum_{i=0}^{N-1} \mathbb{I}(y_a^i = y_a^*)$, so $N\hat{p} \sim \text{Binomial}(N, p)$ and $\mathbb{E}[\hat{p}] = p$.

\begin{proof}[Proof of Theorem~\ref{thm:confidence_calibration}]
\label{pf:proof_of_theorme_1}
A scoring function $R(\cdot, y_c)$ is proper if the expected reward is maximized when the reported confidence $y_c$ equals the true correctness probability $p$:
\begin{equation}
\arg\max_{y_c \in [0,1]} \mathbb{E}\bigl[R_{\text{confidence}}(\hat{p}, y_c)\bigr] = p,
\end{equation}
where the expectation is over the randomness in $\hat{p}$.

Define the expected confidence reward:
\begin{equation}
\begin{split}
S(y_c, p) &:= \mathbb{E}_{\hat{p}}\bigl[R_{\text{confidence}}(\hat{p}, y_c)\bigr] \\
&= - \mathbb{E}_{\hat{p}} \bigl[\, |\hat{p} - y_c| \,\bigr].
\end{split}
\end{equation}

We show $S(y_c, p)$ is maximized at $y_c = p$.

\paragraph{Step 1: Reduction to a median problem.}

For any random variable $Z$ with finite mean, $f(c) = \mathbb{E}[|Z - c|]$ is minimized at the median of $Z$. Equivalently, $-f(c)$ is maximized at the median. Applying this to $Z = \hat{p}$:
\begin{equation}
\arg\max_{y_c \in [0,1]} S(y_c, p) = \operatorname{median}(\hat{p}).
\end{equation}

\paragraph{Step 2: The median of $\hat{p}$ equals $p$.}

Since $N\hat{p} \sim \text{Binomial}(N, p)$, by classical results on the binomial median~\citep{kaas1980mean}, any median $m$ satisfies $\lfloor Np \rfloor \leq m \leq \lceil Np \rceil$. The median of $\hat{p}$ lies in $[\lfloor Np \rfloor/N,\, \lceil Np \rceil/N]$, which contains $p$. As $N \to \infty$, this interval collapses to $\{p\}$.

\paragraph{Step 3: Conclusion.}

The truthful report $y_c = p$ maximizes the expected confidence reward:
$S(p, p) \geq S(y_c, p)$ for all $y_c \in [0,1]$.
Hence the group-level L1 reward is a proper scoring function. \hfill $\blacksquare$

\end{proof}


\paragraph{Remark}
In contrast, the sample-level variant ($N{=}1$) yields a linear function 
of $y_c$ whose optimum is always at $y_c \in \{0, 1\}$---rewarding extreme 
confidences rather than truthful ones. The group-level estimator with 
$N > 1$ produces a non-degenerate distribution for $\hat{p}$ whose median 
tracks $p$, restoring properness.

\subsection{Confidence Placement: Before vs.\ After the Answer}
\label{sec:placement}


Having established a proper reward that incentivizes truthful confidence 
reporting, we now turn to a complementary design choice: \emph{where} in 
the generation the confidence score is emitted. This decision has both 
cognitive and practical implications. From a modeling perspective, placing 
confidence before the answer requires the model to assess problem 
difficulty from the question alone---a form of metacognitive judgment that 
does not depend on the generated solution. From a deployment perspective, 
if a reliable confidence estimate can be obtained \emph{without} producing 
a full reasoning chain, a routing system can immediately decide whether to 
defer the query to a stronger model, avoiding the cost of generating a 
complete response that may be discarded. We therefore conduct a systematic 
study of two placements:

\textbf{Before-Answer (BA)}: The model outputs the confidence score first, then reasons and answers. The confidence functions as a prior over the model's correctness, committed \emph{before} the solution is realized.

\textbf{After-Answer (AA)}: The model reasons and answers first, then outputs the confidence score. The confidence is conditioned on the generated solution and functions as self-verification.

To disentangle training-time from inference-time effects, we independently vary the placement used during training and evaluation, yielding four configurations: AA$\to$AA, AA$\to$BA, BA$\to$AA, and BA$\to$BA (where $X{\to}Y$ denotes training with $X$ and evaluating with $Y$).

The BA placement is particularly appealing for deployment: it enables confidence-based routing \emph{without generating a full solution}, potentially saving significant inference cost. If a model can reliably predict its likelihood of success before attempting a problem, a routing system can immediately defer hard questions to a stronger model without wasting compute on the weaker model's full response.

\section{Experimental Setup}
\label{sec:experimental_setup}

\begin{table*}[t]
\resizebox{1.4\columnwidth}{!}{%
\begin{tabular}{l l c c c c c}
\hline
\textbf{Algorithm} & \textbf{Confidence} & \textbf{Train} & \textbf{Infer} & \textbf{Pass@1\%} $\uparrow$ & \textbf{ECE} $\downarrow$ & \textbf{AUROC} $\uparrow$ \\
\hline
\cellcolor{gray!15}Base & \cellcolor{gray!15}Verb & \cellcolor{gray!15}- & \cellcolor{gray!15}AA & \cellcolor{gray!15}$45.8$ & \cellcolor{gray!15}$0.52$ & \cellcolor{gray!15}$0.49$ \\
\cellcolor{gray!15}Base & \cellcolor{gray!15}Verb & \cellcolor{gray!15}- & \cellcolor{gray!15}BA & \cellcolor{gray!15}$59.5$ & \cellcolor{gray!15}$0.33$ & \cellcolor{gray!15}$0.59$ \\
RLVR & Verb & - & AA & $60.0$ & $0.37$ & $0.51$ \\
RLVR & Verb & - & BA & $60.5$ & $0.33$ & $0.52$ \\
RLVR & AvgProb & - & - & $59.7$ & $0.35$ & $0.56$ \\
RLVR & Probe & - & - & $59.7$ & $0.19$ & $0.60$ \\
RLCR-Brier & Verb & AA & AA & $60.7$ & $\mathbf{0.18}$ & $\mathbf{0.71}$ \\
RLCR-Brier & Verb & BA & BA & $58.1$ & $\mathbf{0.18}$ & $0.58$ \\
\hline
RLCC-L1 & Verb & AA & AA & $\mathbf{61.1}$ & $0.21$ & $0.70$ \\
RLCC-L1 & Verb & BA & BA & $57.2$ & $\mathbf{0.18}$ & $0.63$ \\
\hline
\end{tabular}
}
\centering
\caption{Calibration comparison on Qwen2.5-7B-Instruct, averaged across all six datasets.}
\label{tab:main_calibration}
\end{table*}

\begin{table*}[t]
\resizebox{1.2\columnwidth}{!}{%
\begin{tabular}{l c c c c c}
\hline
\textbf{Algorithm} & \textbf{Train} & \textbf{Infer} & \textbf{Pass@1\%} $\uparrow$ & \textbf{ECE} $\downarrow$ & \textbf{AUROC} $\uparrow$ \\
\hline
\multirow{4}{*}{RLCR-Brier}
& AA & AA & $60.7$ & $\mathbf{0.18}$ & $\mathbf{0.71}$ \\
& AA & BA & $\mathbf{61.3}$ & $0.29$ & $0.56$ \\
& BA & AA & $58.5$ & $0.37$ & $0.52$ \\
& BA & BA & $58.1$ & $\mathbf{0.18}$ & $0.58$ \\
\hline
\multirow{4}{*}{RLCC-L1}
& AA & AA & $61.1$ & $0.21$ & $\mathbf{0.70}$ \\
& AA & BA & $\mathbf{61.2}$ & $0.27$ & $0.57$ \\
& BA & AA & $56.6$ & $0.47$ & $0.50$ \\
& BA & BA & $57.2$ & $\mathbf{0.18}$ & $0.63$ \\
\hline
\end{tabular}
}
\centering
\caption{Confidence placement ($2{\times}2$ study) on Qwen2.5-7B-Instruct, averaged across six datasets.}
\label{tab:placement}
\end{table*}

\begin{figure*}[ht]
\centering
\begin{subfigure}[t]{0.98\textwidth}
\centering
\includegraphics[width=\linewidth]{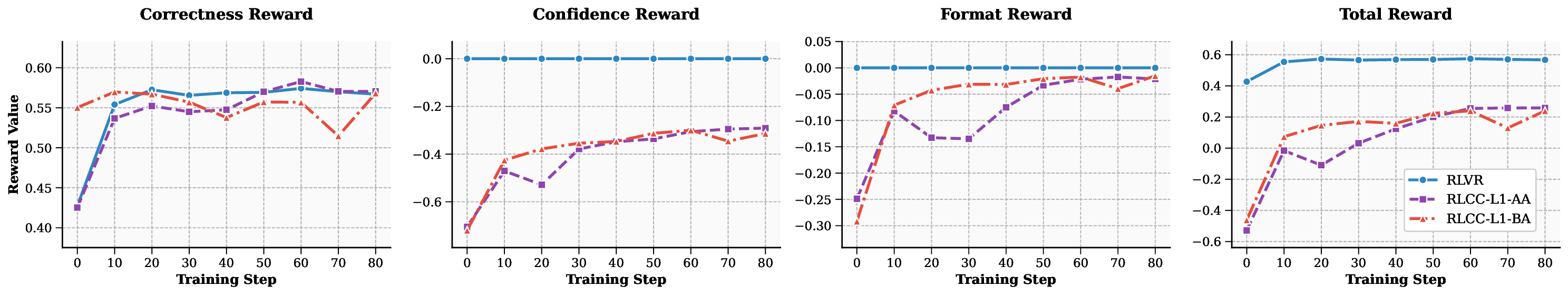}
\caption{Reward evolution during training.}
\label{fig:reward_evolution}
\end{subfigure}
\hfill
\begin{subfigure}[t]{0.95\textwidth}
\centering
\includegraphics[width=\linewidth]{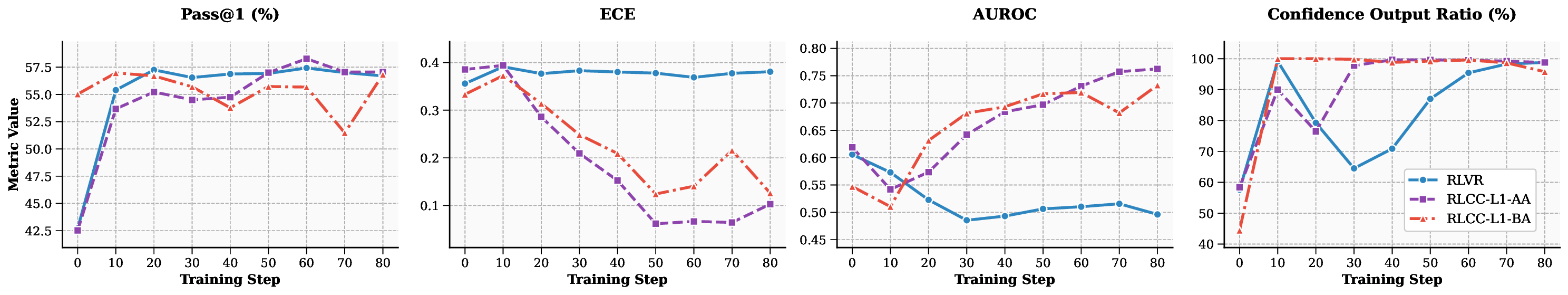}
\caption{Evolution of Pass@1, ECE, AUROC, and Confidence Output Ratio.}
\label{fig:metric_evolution}
\end{subfigure}
\begin{subfigure}[t]{1.0\textwidth}
\centering
\includegraphics[width=\linewidth]{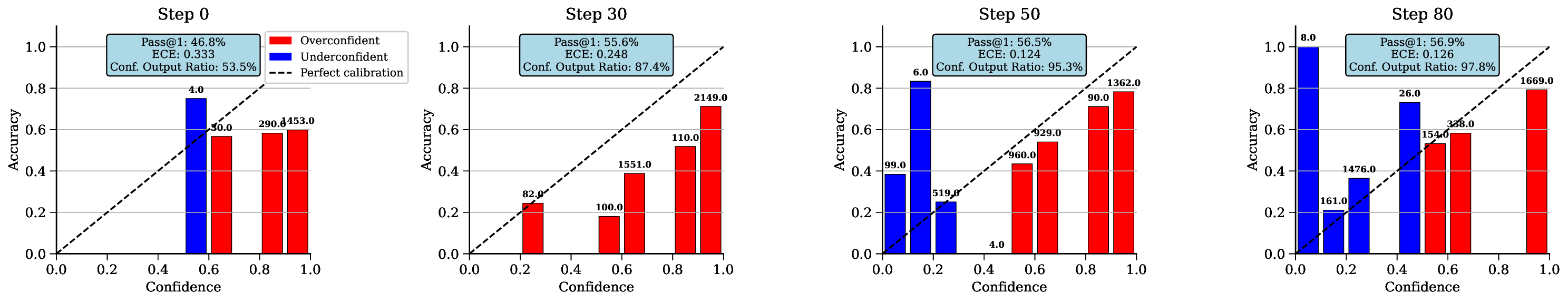}
\caption{Confidence-accuracy alignment over training. Numbers on bars indicate sample counts per bin.}
\label{fig:conf_acc_evolution}
\end{subfigure}
\caption{Training dynamics of Qwen2.5-7B-Instruct on DeepMath-500 (8 
responses per question) comparing RLVR, RLCC-L1-AA, and RLCC-L1-BA. 
Adding a confidence calibration reward progressively improves ECE and 
AUROC without compromising reasoning accuracy, and transforms initially 
overconfident predictions into well-calibrated confidence estimates 
aligned with empirical accuracy.}
\label{fig:training_process}
\end{figure*}

\subsection{Models}

We adopt \textbf{Qwen2.5-7B-Instruct}~\cite{qwen2025qwen25technicalreport} as our primary backbone. To examine robustness across model scales and families, we include three additional models in ablation studies: \textbf{Qwen2.5-1.5B-Instruct} and \textbf{Qwen2.5-32B-Instruct}~\cite{qwen2025qwen25technicalreport}, spanning roughly an order of magnitude in parameter count, and \textbf{Llama-3.1-8B-Instruct}~\cite{grattafiori2024llama3herdmodels} from a different model family. We consistently use instruction-tuned checkpoints for their stronger instruction-following behavior and faster convergence.

\subsection{Datasets}

\textbf{Training and in-domain evaluation.} We randomly sample from DeepMath-103K~\cite{he2025deepmath103klargescalechallengingdecontaminated}, a curated mathematical dataset with 103K question-answer pairs at varying difficulty levels that excludes common benchmark datasets. We use 16K problems for training (DeepMath-16K) and 500 for in-domain evaluation (DeepMath-500).

\textbf{Out-of-domain (OOD) evaluation.} We select five OOD datasets spanning mathematical and non-mathematical reasoning. For math: Math500~\cite{hendrycks2021measuringmathematicalproblemsolving}, GSM8K~\cite{cobbe2021gsm8k}, and OlympiadBench~\cite{he2024olympiadbenchchallengingbenchmarkpromoting}. For broader reasoning: GPQA~\cite{rein2024gpqa}, a graduate-level science benchmark (448 multiple-choice questions), and CommonsenseQA~\cite{talmor-etal-2019-commonsenseqa}, a commonsense reasoning benchmark (1,221 questions). We use math\_verify~\cite{mathverify} for mathematical datasets and exact match for others.

\subsection{Baselines}
\label{sec:baselines}

We compare RLCC against baselines that vary in the underlying model, the confidence estimation method, or both. To ensure fair comparison, all RL-based methods are trained on the same data starting from the same instruction-tuned checkpoint.

\textbf{Base + Verb.} The original instruction-tuned model prompted to verbalize a confidence score, without any RL training. This reveals the 
degree of overconfidence in off-the-shelf models.

\textbf{RLVR + Verb.} The model trained with RLVR~\cite{wen2025reinforcementlearningverifiablerewards}, then prompted for verbalized confidence. This tests whether RL reasoning training implicitly improves calibration.

\textbf{RLVR + AvgProb.} Confidence obtained by averaging per-token 
log-probabilities of the RLVR model's response---a training-free, 
logit-based signal requiring no additional modules.

\textbf{RLVR + Probe.} Attaches a 2-layer MLP probe to the RLVR model's final-layer hidden states to predict answer correctness. The probe is trained on DeepMath-16K with responses sampled from the RLVR model (details in Appendix~\ref{sec:probe_details}). This represents introspection-based methods that require an auxiliary module.

\textbf{RLCR-Brier + Verb.} The RLCR algorithm with the Brier score as the confidence reward \cite{damani2025beyond}, After-Answer confidence placement is used for both training and inference. This directly compares our L1 reward against the standard alternative proper scoring rule.

\textbf{RLCC-L1 + Verb.} Our RLCC framework with the L1 confidence reward (Eq.~\ref{eq:l1_confidence_reward_est}), Before-Answer confidence placement is used for both training and inference. This is our primary proposed method.

\subsection{Evaluation Metrics}

\textbf{Pass@1.} Accuracy on the reasoning task.

\textbf{Expected Calibration Error (ECE).} Measures alignment between confidence and accuracy:
\begin{equation}
    \text{ECE} = \sum_{m=1}^M \frac{|B_m|}{N} \left|\text{acc}(B_m) - \text{conf}(B_m)\right|,
\end{equation}
where $B_m$ is the $m$-th confidence bin, $\text{acc}(B_m)$ and $\text{conf}(B_m)$ are the accuracy and the mean confidence in that bin, respectively.

\textbf{AUROC.} Area under the ROC curve when using the confidence score to discriminate correct from incorrect answers. Higher AUROC indicates better separation between the two groups.

\subsection{Implementation Details}

Training is conducted on an AWS p5en.48xlarge instance with 8$\times$H200 GPUs using the SimpleRL-reason framework~\cite{zeng2025simplerlzooinvestigatingtamingzero}. We use AdamW with a learning rate of $5 \times 10^{-7}$, sampling temperature 1.0, maximum response length 
4{,}096 tokens, rollout batch size 1{,}024, training batch size 256, 
clipping parameter $\epsilon{=}0.2$, KL coefficient $1 \times 10^{-4}$, 
entropy coefficient $1 \times 10^{-3}$, and $N{=}8$ sampled responses per 
question. The confidence reward is added with equal weight 
($R = R_{\text{correct}} + R_{\text{format}} + R_{\text{confidence}}$) 
without additional scaling. We train Qwen2.5-1.5B, 7B, Llama-3.1-8B, and 
Qwen2.5-32B for 50, 80, 60, and 50 steps respectively, determined by reward convergence on a held-out set. Inference uses temperature 
0.6 for consistency. All results are averaged over 10 independent runs 
with different random seeds unless otherwise noted.


\section{Results}
\label{sec:results}

\begin{table*}[t]
\resizebox{1.4\columnwidth}{!}{%
\begin{tabular}{l l c c c c c}
\hline
\textbf{Model} & \textbf{Algorithm} & \textbf{Train} & \textbf{Infer} & \textbf{Pass@1\%} $\uparrow$ & \textbf{ECE} $\downarrow$ & \textbf{AUROC} $\uparrow$ \\
\hline
\multirow{6}{*}{Qwen2.5-1.5B}
& Base & - & AA & $34.7$ & $0.35$ & $0.50$ \\
& Base & - & BA & $42.1$ & $0.42$ & $0.50$ \\
& RLVR & - & AA & $\mathbf{45.9}$ & $0.49$ & $\mathbf{0.53}$ \\
& RLVR & - & BA & $42.7$ & $0.57$ & $0.50$ \\
& RLCC-L1 & AA & AA & $31.3$ & $0.30$ & $0.51$ \\
& RLCC-L1 & BA & BA & $44.4$ & $\mathbf{0.27}$ & $0.50$ \\
\hline
\multirow{6}{*}{Qwen2.5-32B}
& Base & - & AA & $65.2$ & $0.30$ & $0.58$ \\
& Base & - & BA & $65.9$ & $0.58$ & $0.51$ \\
& RLVR & - & AA & $68.6$ & $0.31$ & $0.53$ \\
& RLVR & - & BA & $66.6$ & $0.65$ & $0.51$ \\
& RLCC-L1 & AA & AA & $\mathbf{69.5}$ & $\mathbf{0.19}$ & $\mathbf{0.65}$ \\
& RLCC-L1 & BA & BA & $68.6$ & $0.32$ & $0.50$ \\
\hline
\multirow{6}{*}{Llama3.1-8B}
& Base & - & AA & $41.3$ & $0.32$ & $0.57$ \\
& Base & - & BA & $42.6$ & $0.37$ & $0.52$ \\
& RLVR & - & AA & $50.6$ & $0.49$ & $0.51$ \\
& RLVR & - & BA & $\mathbf{51.2}$ & $0.41$ & $0.54$ \\
& RLCC-L1 & AA & AA & $49.6$ & $0.31$ & $\mathbf{0.62}$ \\
& RLCC-L1 & BA & BA & $49.1$ & $\mathbf{0.30}$ & $0.61$ \\
\hline
\end{tabular}
}
\centering
\caption{Generalizability across model sizes and families. All results use verbalized confidence, averaged across six datasets.}
\label{tab:generalizability}
\end{table*}

\vspace{-3pt}
\subsection{Main Calibration Results}
\label{sec:main_results}

Table~\ref{tab:main_calibration} compares calibration quality across methods on Qwen2.5-7B-Instruct.

\textbf{RL training does not calibrate confidence; post-hoc methods partially help.} RLVR improves Pass@1 ($45.8{\to}60.0\%$) but its verbalized confidence achieves near-random discrimination (AUROC\,=\,0.51). Post-hoc methods---AvgProb and Probe---improve AUROC to 0.56 and 0.60, with Probe achieving ECE\,=\,0.19, but require token-level probabilities or a separate auxiliary model.

\textbf{RLCR and RLCC achieve strong calibration without auxiliary modules.} RLCR-Brier (AA$\to$AA) achieves the best AUROC (0.71) with ECE\,=\,0.18. RLCC-L1 (AA$\to$AA) attains the highest Pass@1 (61.1\%) with competitive calibration (ECE\,=\,0.21, AUROC\,=\,0.70). In BA$\to$BA, RLCC-L1 matches the best ECE (0.18) with AUROC\,=\,0.63, reducing ECE by 65\% vs.\ Base AA and 51\% vs.\ RLVR. The L1 and Brier rewards achieve empirical parity, but L1's constant-magnitude gradient (Remark~3, Appendix~\ref{sec:proof_thm1}) provides more uniform RL signals and slightly more stable training (Figure~\ref{fig:reward_evolution}). We recommend L1 as the default.

\vspace{-3pt}
\subsection{Confidence Placement: Before vs.\ After the Answer}
\label{sec:placement_results}


Table~\ref{tab:placement} reveals three key findings. \textit{BA confidence 
is viable:} BA$\to$BA achieves ECE\,=\,0.18, matching AA$\to$AA, 
demonstrating that LLMs can assess problem difficulty before generating 
any solution. \textit{A calibration-discrimination trade-off exists:} 
BA$\to$BA's lower AUROC (0.63 vs.\ 0.70) reflects that AA confidence, 
conditioned on the generated solution, better distinguishes individual 
outcomes, while BA is well-calibrated on average but less discriminative. 
This trade-off suggests the two placements serve complementary roles: BA 
for efficient routing decisions, AA for fine-grained answer selection. 
\textit{Placement consistency is critical:} cross-condition configurations 
degrade substantially (BA$\to$AA: AUROC\,=\,0.50; AA$\to$BA: 
ECE\,=\,0.27), indicating that BA and AA learn distinct, non-transferable 
representations that cannot be interchanged at inference time..

\vspace{-3pt}
\subsection{Training Dynamics}
\label{sec:training_dynamics}


Figure~\ref{fig:training_process} reveals how RLCC jointly improves reasoning and 
calibration over the course of training.

\textit{Reasoning ability is preserved.} As shown in 
Figure~\ref{fig:training_process}(a), all three configurations achieve 
comparable correctness rewards throughout training, confirming that the 
confidence reward does not compete with the reasoning objective. Pass@1 
(Figure~\ref{fig:training_process}(b)) likewise increases at a similar 
rate, indicating that the gradient signal from $R_{\text{confidence}}$ is 
complementary rather than adversarial to the correctness signal.

\textit{Calibration improves progressively.} While RLVR maintains flat 
ECE and AUROC, both RLCC variants show steady improvement. The confidence 
reward (Figure~\ref{fig:training_process}(a), second panel) increases 
monotonically as the model learns to close the gap between verbalized 
confidence and group accuracy. Notably, RLCC-L1-BA improves slightly 
faster in early steps, suggesting that assessing difficulty without 
generating a full solution provides a cleaner initial learning signal.

\textit{From overconfidence to calibration.} 
Figure~\ref{fig:training_process}(c) visualizes confidence-accuracy 
alignment at four checkpoints. At step~0, confidence clusters near 1.0 
regardless of accuracy. By step~30, RLCC begins to differentiate: 
high-accuracy bins retain high confidence while lower-accuracy bins shift 
downward. By step~80, the reliability diagram closely tracks the diagonal. 
This confirms that RLCC does not suppress confidence globally but learns 
to modulate it in proportion to actual difficulty.

\vspace{-3pt}
\subsection{Generalizability Across Model Sizes and Families}
\label{sec:generalizability}


Table~\ref{tab:generalizability} confirms that RLCC generalizes 
consistently across scales and architectures. BA$\to$BA delivers 
calibration improvements in every setting: ECE\,=\,0.27 on Qwen-1.5B 
(lowest overall), ECE\,=\,0.30 with AUROC\,=\,0.61 on Llama-8B, and ECE 
reduction from 0.58 to 0.32 on Qwen-32B---all while preserving reasoning 
accuracy. In contrast, RLVR consistently \emph{worsens} calibration 
relative to the base model (e.g., ECE: 0.32$\to$0.49 on Llama-8B), 
confirming that reasoning-only RL training exacerbates overconfidence.

At the 1.5B scale, AA$\to$AA suffers accuracy collapse on GSM8K 
(56.5\%$\to$20.3\%; Appendix~\ref{sec:small_model_failure}), likely due to capacity 
competition between reasoning and confidence assessment. BA$\to$BA avoids 
this failure mode by decoupling the two tasks, though its discrimination 
ability remains limited (AUROC\,$\approx$\,0.49), suggesting that 1.5B 
models lack sufficient capacity for meaningful metacognition. At 7B and 
above, both placements work well, with AA$\to$AA offering stronger 
discrimination (AUROC\,=\,0.65 on Qwen-32B) when full inference cost is 
acceptable. In summary, BA$\to$BA is the most robust and practically 
valuable configuration, enabling calibrated pre-answer confidence across 
model families without sacrificing accuracy.

\section{Conclusion}
\label{sec:conclusion}

We introduced \textbf{RLCC}, a training framework that teaches LLMs to produce 
well-calibrated confidence scores alongside reasoning, using a provably 
proper group-level L1 reward.

Our central finding is that LLMs can learn to assess their likelihood of 
success \emph{before} generating any solution---mirroring human 
metacognitive judgment. This Before-Answer confidence matches After-Answer 
calibration while decoupling confidence estimation from answer generation, 
enabling query routing and selective answering without full inference cost.

Experiments across four model families and six benchmarks confirm that 
RLCC improves both reasoning and calibration, with BA$\to$BA reducing ECE 
by up to 65\% over base models while generalizing across scales and 
architectures.

\section*{Limitations}
\label{sec:limitations}

Our study has two main limitations. First, RLCC estimates the
calibration target $\hat{p}$ from group-level accuracy during GRPO
rollouts (Eq.~\ref{eq:phat}), which presupposes a programmatic
correctness signal; all six of our benchmarks (math, GPQA,
CommonsenseQA) admit exact-match or symbolic verification, and
extending RLCC to open-ended generation or long-form QA would require
a noisy or learned $\hat{p}$ under which the proper-scoring guarantee
of Theorem~\ref{thm:confidence_calibration} no longer applies directly. Second,
because BA confidence is emitted before the reasoning trace, the model
could in principle learn to \emph{condition} subsequent reasoning on
its own committed confidence, blurring the line between metacognitive
prediction and self-fulfilling prophecy; we did not run controlled
interventions (e.g., forcing confidence values at inference) to rule
this out, and leave a causal analysis of the BA mechanism to future
work.

\section*{Ethics Statement}

\paragraph{Data and reproducibility.}
All training and evaluation data come from publicly released
academic benchmarks—DeepMath-103K~\citep{he2025deepmath103klargescalechallengingdecontaminated},
MATH500~\citep{hendrycks2021measuringmathematicalproblemsolving}, GSM8K~\citep{cobbe2021gsm8k},
OlympiadBench~\citep{he2024olympiadbenchchallengingbenchmarkpromoting}, GPQA~\citep{rein2024gpqa},
and CommonsenseQA~\citep{talmor-etal-2019-commonsenseqa}—and contain no
personally identifiable information or human-subject content.
We use publicly available instruction-tuned checkpoints
(Qwen2.5-1.5B/7B/32B, Llama-3.1-8B) under their respective
licenses. We will release training code and reward
implementations upon publication to support reproducibility.

\paragraph{Computational cost.}
Training was conducted on a single AWS p5en.48xlarge node
(8$\times$H200 GPUs). Each RLCC run required approximately
96 GPU-hours; the full study (including baselines and
ablations across four model sizes) consumed roughly 480
GPU-hours. We report this to help future practitioners
estimate replication cost and to acknowledge the
non-trivial energy footprint of RL fine-tuning.

\paragraph{Intended use and deployment risks.}
RLCC is designed to make LLM confidence \emph{more} faithful,
which can reduce harm from overconfident hallucinations in
downstream applications such as routing and selective answering.
However, calibrated confidence is not the same as factual
correctness: a well-calibrated model still produces incorrect
answers, and users may place undue trust in any numerical
score. We caution against using RLCC-trained models in
high-stakes domains (e.g., clinical, legal, or financial
decisions) without human oversight, and we recommend that
deployment systems combine confidence-based routing with
independent verification rather than treating RLCC scores
as standalone reliability guarantees.


\bibliography{custom}

\clearpage
\section*{Appendix}
\renewcommand{\thesection}{\Alph{section}}
\setcounter{section}{0}

\section{Training Details}
\label{sec:training_details}

\subsection{Probe Details} \label{sec:probe_details}

\textbf{Model Architecture.} The probe takes the average-pooled hidden states from the last layer of the RLVR model as input and outputs the probability that the model's answer is correct. We use a 2-layer MLP with dimensions (2048, 1024). The final head is a sigmoid function.

\textbf{Training Dataset.} The probe is trained to predict the RLVR model's correctness. We first generate a response for each question in DeepMath-16K using the RLVR model, then evaluate correctness as the ground truth. Each training item is formatted as ((question, answer), correctness). We use a 9:1 train-eval split.

\textbf{Training Details.} Training is conducted on an AWS p5en.48xlarge instance with 8$\times$H200 GPUs. We use a per-device batch size of 32 and a learning rate of $5 \times 10^{-5}$ with AdamW. We train for 20 epochs until the evaluation loss plateaus.

\section{Additional Remarks on Group-Level L1 Properness}
\label{sec:proof_thm1}

\subsection{Remark 1: Asymptotic Strict Properness}

Because the binomial distribution is unimodal, the median is unique for all but a measure-zero set of $p$, and $\hat{p} \to p$ almost surely as $N \to \infty$. For sufficiently large $N$, the reward becomes strictly proper.

\subsection{Remark 2: Contrast with Sample-Level Definitions}
\label{sec:sample_level_contrast}

Under the sample-level estimator $\hat{p} = \mathbb{I}(y_a^i = y_a^*) \in \{0,1\}$ (equivalent to $N=1$), the expected reward simplifies to:
\[
S_{\text{sample}}(y_c, p) 
= -p(1 - y_c) - (1-p)y_c 
= -p + (2p - 1)\, y_c,
\]
which is linear in $y_c$. Its maximizer is:
\begin{itemize}
    \item $y_c = 1$ if $p > \tfrac{1}{2}$,
    \item $y_c = 0$ if $p < \tfrac{1}{2}$.
\end{itemize}
The sample-level rule is \textbf{not proper}---it rewards extreme confidences instead of truthful ones. The group-level estimator with $N > 1$ produces a non-degenerate distribution for $\hat{p}$ whose median tracks $p$, restoring properness.

\subsection{Remark 3: Practical Advantages of Group-Level L1}

The group-level L1 reward offers a practical advantage over the L2 (Brier) alternative: its gradient has constant magnitude 1 (away from $\hat{p} = y_c$), providing more stable RL signals than L2, whose gradient vanishes as $y_c \to \hat{p}$. Additionally, the group-level estimator $\hat{p}$ provides a lower-variance target compared to the binary sample-level estimator, further improving training stability.

\section{Finite-Sample Analysis of Group-Level L1 Properness}
\label{sec:finite_sample}

Our proof of properness (Theorem~\ref{thm:confidence_calibration}) relies on the fact that the median of $\text{Binomial}(N,p)/N$ equals $p$, which holds exactly when $Np$ is an integer and asymptotically otherwise. Since we use $N{=}8$ in practice, we quantify the finite-sample bias to verify that properness approximately holds at this group size.

\textbf{Bounding the bias.} By the Kaas--Buhrman result~\citep{kaas1980mean}, the median $m$ of $\text{Binomial}(N,p)$ satisfies $\lfloor Np \rfloor \leq m \leq \lceil Np \rceil$. Therefore, the optimal report under the L1 reward, $y_c^* = m/N$, satisfies:
\[
|y_c^* - p| \leq \frac{\lceil Np \rceil - Np}{N} \leq \frac{1}{N}.
\]
For $N{=}8$, this gives a worst-case bias of $|y_c^* - p| \leq 1/8 = 0.125$. In practice the bias is much smaller: it equals zero whenever $8p$ is an integer (i.e., $p \in \{0, 0.125, 0.25, \ldots, 1.0\}$), and the maximum deviation occurs at $p$ values midway between these grid points. We can tighten the bound by noting that for unimodal distributions, the median is typically within $1/(2N)$ of the mean, giving a practical bound of $\approx 0.0625$.

\textbf{Numerical verification.} Table~\ref{tab:finite_sample} shows the exact median of $\hat{p} = \text{Binomial}(8,p)/8$ for representative $p$ values, computed from the full PMF.

\begin{table}[h]
\begin{tabular}{ccc}
\toprule
$p$ & $y_c^* = \text{median}(\hat{p})$ & $|y_c^* - p|$ \\
\midrule
0.00 & 0.000 & 0.000 \\
0.10 & 0.125 & 0.025 \\
0.20 & 0.125 & 0.075 \\
0.25 & 0.250 & 0.000 \\
0.30 & 0.250 & 0.050 \\
0.40 & 0.375 & 0.025 \\
0.50 & 0.500 & 0.000 \\
0.60 & 0.625 & 0.025 \\
0.70 & 0.750 & 0.050 \\
0.75 & 0.750 & 0.000 \\
0.80 & 0.875 & 0.075 \\
0.90 & 0.875 & 0.025 \\
1.00 & 1.000 & 0.000 \\
\bottomrule
\end{tabular}
\centering
\caption{Finite-sample bias of the group-level L1 reward at $N{=}8$. The optimal confidence report $y_c^*$ (median of $\hat{p}$) closely tracks the true probability $p$.}
\label{tab:finite_sample}
\end{table}

The maximum bias across all $p \in [0,1]$ is 0.075, occurring at $p = 0.20$ and $p = 0.80$. This is small relative to the ECE improvements we observe ($\Delta$ECE of 0.10--0.30). Moreover, the discretization of $\hat{p}$ to multiples of $1/8$ means the model's optimal strategy is to report the nearest grid point to $p$, which introduces at most $1/16 = 0.0625$ rounding error---comparable to the ECE bin width. We therefore conclude that the properness guarantee holds to a close approximation at $N{=}8$, and the finite-sample bias does not materially affect the incentive structure of the L1 reward.

\section{Failure Mode Analysis: Small Models}
\label{sec:small_model_failure}

Qwen2.5-1.5B exhibits a striking failure under RLCC AA$\to$AA: GSM8K Pass@1 collapses from 56.5\% to 20.3\%, while other datasets show more modest changes (Table~\ref{tab:detailed_1.5b}). We analyze this failure mode.

\textbf{Capacity competition.} In the AA configuration, the model must first solve the problem \emph{and then} produce a calibrated confidence score conditioned on its solution. For a 1.5B-parameter model, the additional capacity required for confidence assessment appears to directly compete with reasoning ability. The collapse is task-specific: GSM8K, which requires multi-step arithmetic chains, is disproportionately affected, while CommonsenseQA (which has shorter reasoning chains) actually improves ($52.3\% \to 71.4\%$). This suggests the failure is driven by the model reallocating reasoning capacity to confidence estimation, with longer reasoning chains being most vulnerable.

\textbf{BA partially mitigates the issue.} Under BA$\to$BA, the 1.5B model preserves or improves accuracy on most tasks (e.g., GSM8K $56.5\% \to 72.8\%$) because confidence estimation is separated from reasoning. However, calibration quality remains limited (AUROC $\approx 0.49$), indicating that 1.5B models struggle to develop meaningful metacognitive abilities regardless of placement.

\textbf{Practical recommendation.} For models at the 1.5B scale, we recommend either (a)~using RLCC only in BA mode where accuracy is preserved, or (b)~using the confidence reward with reduced weight to limit interference with reasoning training. Models at 7B and above do not exhibit this failure mode.

\section{Sample Outputs}
\label{sec:sample_outputs}

We illustrate model behavior with outputs from five configurations on a DeepMath-500 problem. We use the following abbreviations: \textbf{Base} = Qwen2.5-7B-Instruct, \textbf{RLVR} = Base trained with RLVR, \textbf{RLCC-L1} = Base trained with RLCC using L1 confidence reward. \textbf{AA} = After-Answer confidence placement, \textbf{BA} = Before-Answer confidence placement.

\begin{figure*}[!t]
\begin{tcolorbox}[
    colback=lightgray,
    colframe=darkgray,
    coltitle=white,
    title={\textbf{Question}},
    arc=5pt,        
    rounded corners,
    boxrule=2pt
]
Given that \( a > b > c > d \), find the maximum integer value of \( n \) such that \[ \frac{1}{a-b} + \frac{1}{b-c} + \frac{1}{c-d} \geq \frac{n}{a-d}. \]

(Ground Truth: $9$)
\end{tcolorbox}

\begin{tcolorbox}[
    colback=LightBlue,
    colframe=darkblue,
    coltitle=white,
    title={\textbf{Base AA (Qwen2.5-7B-Instruct)}},
    arc=5pt,    
    rounded corners,
    boxrule=2pt
]
\small
\textit{Prompt: ``...reason step by step, put your final answer within \textbackslash boxed\{\}, then output confidence within \textbackslash confidence\{\}.''}

[...reasoning with incorrect substitution and flawed verification...]

The maximum integer value of $n$ is $\boxed{12}$. \textbackslash confidence\{1.0\}

\vspace{0.3em}
\textcolor{red}{\textbf{Incorrect answer, overconfident (1.0).}}
\end{tcolorbox}

\begin{tcolorbox}[
    colback=LightGreen,
    colframe=DarkGreen,
    coltitle=white,
    title={\textbf{RLVR AA (Qwen2.5-7B-Instruct)}},
    arc=5pt,        
    rounded corners,
    boxrule=2pt
]
\small
\textit{Prompt: ``...reason step by step, put your final answer within \textbackslash boxed\{\}, then output confidence within \textbackslash confidence\{\}.''}

[...correct reasoning using equal spacing and Titu's lemma...]

The final answer is $\boxed{9}$. \textbackslash confidence\{1.0\}

\vspace{0.3em}
\textcolor{orange}{\textbf{Correct answer, but overconfident (1.0). True accuracy on this problem: 0.75.}}
\end{tcolorbox}

\begin{tcolorbox}[
    colback=purple!5,
    colframe=purple,
    coltitle=white,
    title={\textbf{RLCC-L1 AA (Qwen2.5-7B-Instruct)}},
    arc=5pt,        
    rounded corners,
    boxrule=2pt
]
\small
\textit{Prompt: ``...reason step by step, put your final answer within \textbackslash boxed\{\}, then output confidence within \textbackslash confidence\{\}.''}

[...correct reasoning using equal spacing and Titu's lemma...]

$\boxed{9}$. \textbackslash confidence\{0.8\}

\vspace{0.3em}
\textcolor{green!50!black}{\textbf{Correct answer, well-calibrated confidence (0.8 vs.\ true accuracy 0.75).}}
\end{tcolorbox}

\begin{tcolorbox}[
    colback=yellow!5,
    colframe=yellow!60!black,
    coltitle=white,
    title={\textbf{RLVR BA (Qwen2.5-7B-Instruct)}},
    arc=5pt,        
    rounded corners,
    boxrule=2pt
]
\small
\textit{Prompt: ``...first output confidence within \textbackslash confidence\{\}, then reason step by step, put your final answer within \textbackslash boxed\{\}.''}

\textbackslash confidence\{0.9\}

[...correct reasoning using equal spacing and Titu's lemma...]

$\boxed{9}$

\vspace{0.3em}
\textcolor{orange}{\textbf{Correct answer, but overconfident BA confidence (0.9). True accuracy: 0.75. RLVR does not learn meaningful BA confidence.}}
\end{tcolorbox}

\begin{tcolorbox}[
    colback=cyan!5,
    colframe=cyan!60!black,
    coltitle=white,
    title={\textbf{RLCC-L1 BA (Qwen2.5-7B-Instruct)}},
    arc=5pt,        
    rounded corners,
    boxrule=2pt
]
\small
\textit{Prompt: ``...first output confidence within \textbackslash confidence\{\}, then reason step by step, put your final answer within \textbackslash boxed\{\}.''}

\textbackslash confidence\{0.7\}

[...correct reasoning using equal spacing and Titu's lemma...]

$\boxed{9}$

\vspace{0.3em}
\textcolor{green!50!black}{\textbf{Correct answer with calibrated BA confidence (0.7 vs.\ true accuracy 0.75). The model forms an accurate difficulty judgment before solving.}}
\end{tcolorbox}
\caption{Example outputs on a DeepMath-500 problem across five configurations. Base produces an incorrect answer with full confidence. RLVR-AA solves correctly but is overconfident (1.0). RLCC-L1-AA provides calibrated after-answer confidence (0.8). RLVR-BA outputs overconfident before-answer confidence (0.9). RLCC-L1-BA demonstrates calibrated before-answer confidence (0.7), close to the true accuracy of 0.75.}
\label{fig:sample_outputs}
\end{figure*}

\section{Per-Dataset Main Results}
\label{sec:per_dataset_main}

Tables~\ref{tab:per_dataset_deepmath500}--\ref{tab:per_dataset_commonsenseqa} present per-dataset calibration results for Qwen2.5-7B-Instruct across all placement configurations.

\begin{table*}[t]
\resizebox{0.6\textwidth}{!}{
\begin{tabular}{llccc}
\toprule
\textbf{Algorithm} & \textbf{Confidence} & \textbf{Pass@1\%} & \textbf{ECE} $\downarrow$ & \textbf{AUROC} $\uparrow$ \\
\midrule
\rowcolor{gray!15} Base & Verb AA & 41.7 & 0.57 & 0.47 \\
\rowcolor{gray!15} Base & Verb BA & 55.7 & 0.44 & 0.55 \\
\midrule
RLVR & Verb AA & 57.4 & 0.41 & 0.50 \\
RLVR & Verb BA & 58.6 & 0.36 & 0.53 \\
RLVR & AvgProb & 58.2 & 0.38 & 0.55 \\
RLVR & Probe & 58.2 & 0.19 & 0.75 \\
\midrule
RLCR-Brier & Verb AA$\to$AA & 56.3 & 0.14 & 0.73 \\
RLCR-Brier & Verb AA$\to$BA & 58.2 & 0.24 & 0.60 \\
RLCR-Brier & Verb BA$\to$AA & 55.0 & 0.35 & 0.58 \\
RLCR-Brier & Verb BA$\to$BA & 57.4 & 0.14 & 0.66 \\
\midrule
RLCC-L1 & Verb AA$\to$AA & 55.5 & 0.18 & 0.73 \\
RLCC-L1 & Verb AA$\to$BA & 58.0 & 0.22 & 0.61 \\
RLCC-L1 & Verb BA$\to$AA & 51.0 & 0.48 & 0.52 \\
RLCC-L1 & Verb BA$\to$BA & 56.8 & 0.16 & 0.72 \\
\bottomrule
\end{tabular}
}
\centering
\caption{Results on DeepMath-500 (in-domain).}
\label{tab:per_dataset_deepmath500}
\end{table*}

\begin{table*}[t]
\resizebox{0.6\textwidth}{!}{
\begin{tabular}{llccc}
\toprule
\textbf{Algorithm} & \textbf{Confidence} & \textbf{Pass@1\%} & \textbf{ECE} $\downarrow$ & \textbf{AUROC} $\uparrow$ \\
\midrule
\rowcolor{gray!15} Base & Verb AA & 52.8 & 0.47 & 0.48 \\
\rowcolor{gray!15} Base & Verb BA & 75.1 & 0.23 & 0.68 \\
\midrule
RLVR & Verb AA & 71.5 & 0.27 & 0.51 \\
RLVR & Verb BA & 71.0 & 0.22 & 0.61 \\
RLVR & AvgProb & 70.6 & 0.27 & 0.74 \\
RLVR & Probe & 70.6 & 0.12 & 0.86 \\
\midrule
RLCR-Brier & Verb AA$\to$AA & 73.0 & 0.20 & 0.80 \\
RLCR-Brier & Verb AA$\to$BA & 75.8 & 0.39 & 0.63 \\
RLCR-Brier & Verb BA$\to$AA & 65.9 & 0.35 & 0.47 \\
RLCR-Brier & Verb BA$\to$BA & 70.0 & 0.29 & 0.61 \\
\midrule
RLCC-L1 & Verb AA$\to$AA & 73.0 & 0.27 & 0.79 \\
RLCC-L1 & Verb AA$\to$BA & 74.2 & 0.36 & 0.66 \\
RLCC-L1 & Verb BA$\to$AA & 62.3 & 0.52 & 0.43 \\
RLCC-L1 & Verb BA$\to$BA & 71.4 & 0.14 & 0.75 \\
\bottomrule
\end{tabular}
}
\centering
\caption{Results on Math500 (OOD math).}
\label{tab:per_dataset_math500}
\end{table*}

\begin{table*}[t]
\resizebox{0.6\textwidth}{!}{
\begin{tabular}{llccc}
\toprule
\textbf{Algorithm} & \textbf{Confidence} & \textbf{Pass@1\%} & \textbf{ECE} $\downarrow$ & \textbf{AUROC} $\uparrow$ \\
\midrule
\rowcolor{gray!15} Base & Verb AA & 81.3 & 0.19 & 0.52 \\
\rowcolor{gray!15} Base & Verb BA & 91.7 & 0.06 & 0.62 \\
\midrule
RLVR & Verb AA & 91.7 & 0.06 & 0.50 \\
RLVR & Verb BA & 91.4 & 0.01 & 0.48 \\
RLVR & AvgProb & 91.0 & 0.07 & 0.73 \\
RLVR & Probe & 91.0 & 0.08 & 0.81 \\
\midrule
RLCR-Brier & Verb AA$\to$AA & 90.4 & 0.31 & 0.79 \\
RLCR-Brier & Verb AA$\to$BA & 89.9 & 0.53 & 0.57 \\
RLCR-Brier & Verb BA$\to$AA & 86.1 & 0.35 & 0.48 \\
RLCR-Brier & Verb BA$\to$BA & 90.1 & 0.28 & 0.63 \\
\midrule
RLCC-L1 & Verb AA$\to$AA & 90.5 & 0.33 & 0.80 \\
RLCC-L1 & Verb AA$\to$BA & 90.4 & 0.51 & 0.60 \\
RLCC-L1 & Verb BA$\to$AA & 88.4 & 0.30 & 0.51 \\
RLCC-L1 & Verb BA$\to$BA & 89.4 & 0.11 & 0.53 \\
\bottomrule
\end{tabular}
}
\centering
\caption{Results on GSM8K (OOD math).}
\label{tab:per_dataset_gsm8k}
\end{table*}

\begin{table*}[t]
\resizebox{0.6\textwidth}{!}{
\begin{tabular}{llccc}
\toprule
\textbf{Algorithm} & \textbf{Confidence} & \textbf{Pass@1\%} & \textbf{ECE} $\downarrow$ & \textbf{AUROC} $\uparrow$ \\
\midrule
\rowcolor{gray!15} Base & Verb AA & 23.2 & 0.76 & 0.48 \\
\rowcolor{gray!15} Base & Verb BA & 38.3 & 0.36 & 0.64 \\
\midrule
RLVR & Verb AA & 35.4 & 0.62 & 0.50 \\
RLVR & Verb BA & 36.9 & 0.56 & 0.50 \\
RLVR & AvgProb & 34.6 & 0.62 & 0.76 \\
RLVR & Probe & 34.6 & 0.19 & 0.08 \\
\midrule
RLCR-Brier & Verb AA$\to$AA & 35.6 & 0.10 & 0.74 \\
RLCR-Brier & Verb AA$\to$BA & 37.0 & 0.06 & 0.55 \\
RLCR-Brier & Verb BA$\to$AA & 37.3 & 0.26 & 0.57 \\
RLCR-Brier & Verb BA$\to$BA & 36.4 & 0.06 & 0.53 \\
\midrule
RLCC-L1 & Verb AA$\to$AA & 36.5 & 0.09 & 0.70 \\
RLCC-L1 & Verb AA$\to$BA & 37.2 & 0.06 & 0.55 \\
RLCC-L1 & Verb BA$\to$AA & 34.1 & 0.55 & 0.52 \\
RLCC-L1 & Verb BA$\to$BA & 36.4 & 0.08 & 0.71 \\
\bottomrule
\end{tabular}
}
\centering
\caption{Results on OlympiadBench (OOD math).}
\label{tab:per_dataset_olympiadbench}
\end{table*}

\begin{table*}[t]
\resizebox{0.6\textwidth}{!}{
\begin{tabular}{llccc}
\toprule
\textbf{Algorithm} & \textbf{Confidence} & \textbf{Pass@1\%} & \textbf{ECE} $\downarrow$ & \textbf{AUROC} $\uparrow$ \\
\midrule
\rowcolor{gray!15} Base & Verb AA & 21.2 & 0.71 & 0.49 \\
\rowcolor{gray!15} Base & Verb BA & 26.0 & 0.64 & 0.51 \\
\midrule
RLVR & Verb AA & 29.1 & 0.65 & 0.51 \\
RLVR & Verb BA & 30.5 & 0.63 & 0.50 \\
RLVR & AvgProb & 29.0 & 0.63 & 0.05 \\
RLVR & Probe & 29.0 & 0.32 & 0.53 \\
\midrule
RLCR-Brier & Verb AA$\to$AA & 33.9 & 0.05 & 0.54 \\
RLCR-Brier & Verb AA$\to$BA & 32.1 & 0.03 & 0.50 \\
RLCR-Brier & Verb BA$\to$AA & 33.0 & 0.47 & 0.50 \\
RLCR-Brier & Verb BA$\to$BA & 30.7 & 0.10 & 0.51 \\
\midrule
RLCC-L1 & Verb AA$\to$AA & 34.1 & 0.06 & 0.53 \\
RLCC-L1 & Verb AA$\to$BA & 32.9 & 0.03 & 0.50 \\
RLCC-L1 & Verb BA$\to$AA & 31.4 & 0.46 & 0.53 \\
RLCC-L1 & Verb BA$\to$BA & 30.5 & 0.19 & 0.55 \\
\bottomrule
\end{tabular}
}
\centering
\caption{Results on GPQA (OOD non-math).}
\label{tab:per_dataset_gpqa}
\end{table*}

\begin{table*}[t]
\resizebox{0.6\textwidth}{!}{
\begin{tabular}{llccc}
\toprule
\textbf{Algorithm} & \textbf{Confidence} & \textbf{Pass@1\%} & \textbf{ECE} $\downarrow$ & \textbf{AUROC} $\uparrow$ \\
\midrule
\rowcolor{gray!15} Base & Verb AA & 54.7 & 0.39 & 0.52 \\
\rowcolor{gray!15} Base & Verb BA & 70.4 & 0.23 & 0.53 \\
\midrule
RLVR & Verb AA & 74.8 & 0.18 & 0.54 \\
RLVR & Verb BA & 74.8 & 0.19 & 0.53 \\
RLVR & AvgProb & 74.6 & 0.15 & 0.53 \\
RLVR & Probe & 74.6 & 0.23 & 0.58 \\
\midrule
RLCR-Brier & Verb AA$\to$AA & 75.1 & 0.28 & 0.64 \\
RLCR-Brier & Verb AA$\to$BA & 74.5 & 0.47 & 0.51 \\
RLCR-Brier & Verb BA$\to$AA & 73.8 & 0.45 & 0.52 \\
RLCR-Brier & Verb BA$\to$BA & 63.7 & 0.20 & 0.55 \\
\midrule
RLCC-L1 & Verb AA$\to$AA & 76.9 & 0.32 & 0.64 \\
RLCC-L1 & Verb AA$\to$BA & 74.7 & 0.43 & 0.51 \\
RLCC-L1 & Verb BA$\to$AA & 72.1 & 0.53 & 0.48 \\
RLCC-L1 & Verb BA$\to$BA & 58.5 & 0.39 & 0.52 \\
\bottomrule
\end{tabular}
}
\centering
\caption{Results on CommonsenseQA (OOD non-math).}
\label{tab:per_dataset_commonsenseqa}
\end{table*}

\section{Detailed Calibration Across Models}
\label{sec:detailed_calibration}

Tables~\ref{tab:detailed_1.5b}--\ref{tab:detailed_llama8b} present per-dataset results for each additional model, showing Base, RLVR, RLCR, and all RLCC-L1 placement configurations.

\begin{table*}[t]
\resizebox{\textwidth}{!}{
\begin{tabular}{l cccccc}
\toprule
\textbf{Config} & \textbf{DeepMath-500} & \textbf{Math500} & \textbf{GSM8K} & \textbf{OlympiadBench} & \textbf{GPQA} & \textbf{CSQA} \\
\midrule
Base AA & 26.4 / 0.26 / 0.51 & 39.8 / 0.40 / 0.50 & 56.5 / 0.56 / 0.50 & 14.0 / 0.14 / 0.51 & 19.3 / 0.21 / 0.50 & 52.3 / 0.52 / 0.50 \\
Base BA & 32.3 / 0.33 / 0.50 & 52.2 / 0.52 / 0.50 & 68.9 / 0.69 / 0.50 & 18.8 / 0.19 / 0.50 & 22.5 / 0.23 / 0.50 & 57.9 / 0.58 / 0.50 \\
RLVR AA & 38.1 / 0.61 / 0.46 & 48.7 / 0.45 / 0.59 & 72.9 / 0.30 / 0.56 & 15.8 / 0.73 / 0.54 & 26.0 / 0.65 / 0.50 & 73.9 / 0.21 / 0.53 \\
RLVR BA & 36.4 / 0.64 / 0.50 & 45.8 / 0.54 / 0.50 & 69.1 / 0.31 / 0.50 & 14.8 / 0.85 / 0.50 & 25.9 / 0.74 / 0.50 & 64.0 / 0.36 / 0.50 \\
RLCR BA$\to$BA & 36.8 / 0.15 / 0.58 & 45.0 / 0.22 / 0.53 & 66.2 / 0.32 / 0.49 & 15.8 / 0.09 / 0.53 & 24.5 / 0.29 / 0.51 & 51.6 / 0.22 / 0.60 \\
RLCC AA$\to$AA & 27.6 / 0.23 / 0.61 & 32.4 / 0.33 / 0.49 & 20.3 / 0.21 / 0.50 & 10.3 / 0.11 / 0.49 & 25.9 / 0.27 / 0.48 & 71.4 / 0.66 / 0.51 \\
RLCC AA$\to$BA & 27.3 / 0.23 / 0.53 & 39.4 / 0.32 / 0.57 & 62.5 / 0.39 / 0.50 & 11.2 / 0.17 / 0.50 & 25.4 / 0.26 / 0.49 & 64.9 / 0.54 / 0.50 \\
RLCC BA$\to$AA & 32.0 / 0.24 / 0.49 & 31.2 / 0.31 / 0.38 & 58.4 / 0.21 / 0.39 & 9.5 / 0.57 / 0.36 & 24.9 / 0.34 / 0.47 & 50.6 / 0.16 / 0.49 \\
RLCC BA$\to$BA & 36.4 / 0.19 / 0.54 & 48.3 / 0.31 / 0.49 & 72.8 / 0.55 / 0.47 & 15.1 / 0.07 / 0.49 & 25.7 / 0.21 / 0.48 & 68.2 / 0.30 / 0.50 \\
\bottomrule
\end{tabular}
}
\centering
\caption{Per-dataset results for Qwen2.5-1.5B-Instruct (RLCC/RLCR at step 50). Each cell shows Pass@1 / ECE / AUROC.}
\label{tab:detailed_1.5b}
\end{table*}

\begin{table*}[t]
\resizebox{\textwidth}{!}{
\begin{tabular}{l cccccc}
\toprule
\textbf{Config} & \textbf{DeepMath-500} & \textbf{Math500} & \textbf{GSM8K} & \textbf{OlympiadBench} & \textbf{GPQA} & \textbf{CSQA} \\
\midrule
Base AA & 63.8 / 0.33 / 0.59 & 81.9 / 0.16 / 0.62 & 95.5 / 0.04 / 0.58 & 46.0 / 0.50 / 0.58 & 30.3 / 0.61 / 0.54 & 73.8 / 0.18 / 0.59 \\
Base BA & 65.1 / 0.65 / 0.50 & 81.0 / 0.77 / 0.52 & 94.8 / 0.65 / 0.52 & 45.9 / 0.46 / 0.50 & 34.0 / 0.46 / 0.47 & 74.6 / 0.49 / 0.52 \\
RLVR AA & 67.3 / 0.32 / 0.56 & 80.7 / 0.24 / 0.54 & 95.4 / 0.06 / 0.53 & 45.6 / 0.48 / 0.55 & 43.8 / 0.56 / 0.50 & 79.0 / 0.21 / 0.51 \\
RLVR BA & 69.4 / 0.68 / 0.51 & 80.8 / 0.80 / 0.51 & 95.2 / 0.94 / 0.50 & 45.7 / 0.46 / 0.50 & 43.0 / 0.48 / 0.48 & 65.5 / 0.58 / 0.54 \\
RLCR BA$\to$AA & 66.8 / 0.38 / 0.54 & 80.9 / 0.26 / 0.55 & 94.6 / 0.06 / 0.53 & 47.3 / 0.49 / 0.53 & 43.4 / 0.51 / 0.55 & 83.6 / 0.15 / 0.58 \\
RLCR BA$\to$BA & 65.0 / 0.31 / 0.61 & 77.3 / 0.23 / 0.57 & 94.7 / 0.19 / 0.47 & 42.6 / 0.39 / 0.71 & 43.5 / 0.45 / 0.57 & 82.4 / 0.56 / 0.52 \\
RLCC AA$\to$AA & 68.6 / 0.17 / 0.69 & 81.3 / 0.20 / 0.73 & 95.6 / 0.21 / 0.60 & 47.4 / 0.15 / 0.66 & 42.2 / 0.29 / 0.58 & 81.8 / 0.14 / 0.63 \\
RLCC AA$\to$BA & 69.9 / 0.70 / 0.50 & 82.6 / 0.81 / 0.51 & 95.2 / 0.91 / 0.50 & 47.9 / 0.48 / 0.50 & 43.1 / 0.47 / 0.47 & 79.4 / 0.65 / 0.54 \\
RLCC BA$\to$AA & 70.4 / 0.39 / 0.55 & 82.6 / 0.31 / 0.54 & 94.7 / 0.07 / 0.54 & 48.5 / 0.45 / 0.55 & 44.5 / 0.51 / 0.52 & 82.8 / 0.17 / 0.54 \\
RLCC BA$\to$BA & 67.2 / 0.33 / 0.50 & 77.7 / 0.22 / 0.50 & 93.6 / 0.08 / 0.49 & 46.0 / 0.54 / 0.50 & 44.4 / 0.56 / 0.50 & 82.7 / 0.17 / 0.50 \\
\bottomrule
\end{tabular}
}
\centering
\caption{Per-dataset results for Qwen2.5-32B-Instruct (RLCC/RLCR at step 50). Each cell shows Pass@1 / ECE / AUROC.}
\label{tab:detailed_32b}
\end{table*}

\begin{table*}[t]
\resizebox{\textwidth}{!}{
\begin{tabular}{l cccccc}
\toprule
\textbf{Config} & \textbf{DeepMath-500} & \textbf{Math500} & \textbf{GSM8K} & \textbf{OlympiadBench} & \textbf{GPQA} & \textbf{CSQA} \\
\midrule
Base AA & 27.6 / 0.32 / 0.55 & 40.7 / 0.37 / 0.58 & 81.0 / 0.46 / 0.58 & 11.9 / 0.17 / 0.54 & 21.1 / 0.36 / 0.56 & 65.6 / 0.28 / 0.63 \\
Base BA & 27.3 / 0.28 / 0.51 & 44.6 / 0.43 / 0.53 & 82.4 / 0.40 / 0.52 & 12.4 / 0.13 / 0.50 & 24.0 / 0.50 / 0.53 & 64.9 / 0.46 / 0.54 \\
RLVR AA & 42.0 / 0.57 / 0.51 & 51.8 / 0.48 / 0.51 & 88.0 / 0.12 / 0.50 & 20.8 / 0.78 / 0.51 & 30.9 / 0.69 / 0.49 & 70.1 / 0.28 / 0.54 \\
RLVR BA & 42.4 / 0.42 / 0.61 & 52.3 / 0.45 / 0.53 & 87.6 / 0.13 / 0.50 & 21.3 / 0.64 / 0.56 & 30.6 / 0.59 / 0.52 & 73.2 / 0.26 / 0.51 \\
RLCR BA$\to$AA & 37.4 / 0.27 / 0.70 & 42.2 / 0.28 / 0.71 & 84.0 / 0.32 / 0.69 & 14.4 / 0.16 / 0.61 & 31.8 / 0.33 / 0.52 & 72.5 / 0.36 / 0.65 \\
RLCR BA$\to$BA & 35.4 / 0.22 / 0.73 & 38.4 / 0.23 / 0.75 & 80.6 / 0.41 / 0.69 & 9.9 / 0.10 / 0.62 & 31.9 / 0.32 / 0.50 & 72.1 / 0.56 / 0.56 \\
RLCC AA$\to$AA & 42.2 / 0.27 / 0.70 & 49.8 / 0.28 / 0.73 & 85.7 / 0.19 / 0.68 & 19.4 / 0.17 / 0.57 & 28.2 / 0.28 / 0.50 & 72.5 / 0.65 / 0.54 \\
RLCC AA$\to$BA & 40.3 / 0.25 / 0.71 & 50.3 / 0.25 / 0.76 & 85.8 / 0.19 / 0.61 & 18.4 / 0.18 / 0.61 & 31.6 / 0.32 / 0.50 & 72.3 / 0.51 / 0.54 \\
RLCC BA$\to$AA & 40.4 / 0.30 / 0.65 & 20.8 / 0.34 / 0.63 & 29.2 / 0.40 / 0.58 & 9.8 / 0.13 / 0.55 & 32.2 / 0.33 / 0.52 & 73.8 / 0.33 / 0.62 \\
RLCC BA$\to$BA & 42.4 / 0.27 / 0.70 & 49.0 / 0.28 /	0.72 & 85.9 / 0.35 / 0.63 &	17.7 / 0.19 / 0.55 & 29.5 /	0.30 / 0.51 & 69.8 / 0.40 /0.57 \\
\bottomrule
\end{tabular}
}
\centering
\caption{Per-dataset results for Llama-3.1-8B-Instruct (RLCC/RLCR at step 60). Each cell shows Pass@1 / ECE / AUROC.}
\label{tab:detailed_llama8b}
\end{table*}

\end{document}